\documentclass[letterpaper]{article} 
\usepackage{aaai2027}  
\usepackage[hyphens]{url}  
\usepackage{graphicx} 
\usepackage{natbib}  
\usepackage{caption} 
\usepackage{amsmath}
\usepackage{amsthm}
\usepackage{amssymb}

\usepackage{algorithm}
\usepackage{algorithmic}

\usepackage{newfloat}
\usepackage{listings}
\DeclareCaptionStyle{ruled}{labelfont=normalfont,labelsep=colon,strut=off} 
\floatstyle{ruled}
\newfloat{listing}{tb}{lst}{}
\floatname{listing}{Listing}

\usepackage{booktabs}

\usepackage{multirow, makecell}
\usepackage{textcomp}
\usepackage{xcolor}
\usepackage{siunitx}

\begin{document}
%
\title{Strength Lies in Difference: Complementary Information-Guided Anchor Multi-view Clustering}


\author{
Jipeng Deng\textsuperscript{\rm 1,2},
Weikai Li\textsuperscript{\rm 2,3}\corresponding,
Yang Cao\textsuperscript{\rm 4},
Qilin Wang\textsuperscript{\rm 1,2},
Xinbo Gao\textsuperscript{\rm 5}\corresponding
}

\affiliations{
\textsuperscript{\rm 1} School of Mathematics and Statistics, Chongqing Jiaotong University \\
\textsuperscript{\rm 2} Key Laboratory of Complex Systems Optimization and Intelligent Control of Chongqing Municipal Education Commission, Chongqing Jiaotong University \\
\textsuperscript{\rm 3} School of Computer Science and Artificial Intelligence, Shandong Jianzhu University \\
\textsuperscript{\rm 4} School of Cyber Science and Engineering, Southeast University \\
\textsuperscript{\rm 5} School of Electronic Engineering, Xidian University \\
leeweikai@outlook.com, xbgao@mail.xidian.edu.cn
}

\maketitle

\begin{abstract}
Anchor-based multi-view clustering offers a promising means to substantially reduce model complexity and computational overhead. However, prevailing anchor-based methodologies commonly neglect the heterogeneous yet complementary relationships among features across different views, as well as the intrinsic significance of view-specific information. This omission substantially diminishes both the expressiveness and the discriminative capacity of the resulting consensus representation. To address this limitation, we propose a method termed Complementary Information-Guided Anchor Multi-View Clustering (CIGA-MvC). In this framework, anchors serve as a core mechanism for thoroughly extracting and integrating complementary information across multiple views. Specifically, CIGA-MvC imposes complementary independence constraints to preserve the distinctiveness of each view’s complementary components, while concurrently facilitating the propagation of constraints across views via these anchor points. Consequently, the model learns compact consensus features with enhanced representational capacity. By explicitly disentangling consensus and complementary components, the proposed method improves clustering stability, strengthens the discriminative capability of the consensus representation, and ultimately yields superior overall clustering performance. In contrast to conventional approaches, our framework integrates anchors directly into the representation learning procedure. This architectural design fully exploits complementary information across multiple views while preserving computational efficiency on large-scale datasets. Extensive experiments on widely used benchmark datasets demonstrate that CIGA-MvC achieves higher clustering accuracy and exhibits strong scalability. Overall, it performs comparably to or better than most existing multi-view clustering methods on the majority of evaluated datasets.
\end{abstract}

\begin{links}
\link{Code}{https://github.com/JP-Tilo/CIGA-MvC}
\end{links}

\section{Introduction}

\noindent With the increasing diversity of data sources in the era of big data, multi-view data has become ubiquitous across a wide range of real-world application scenarios \cite{li2021introduction}. Conventional single-view clustering methods are unable to fully exploit the complementary information contained in multiple feature spaces and struggle to address the substantial computational demands imposed by large-scale data. \cite{yang2018multi}. Anchor-based multi-view clustering methods have therefore emerged as a natural development in the field \cite{moujahid2025advanced}. These approaches can effectively accommodate the heterogeneous characteristics of multi-view data, while simultaneously considering both clustering efficiency and accuracy. By selecting a small number of representative anchor samples to substitute for the original data, they substantially reduce the computational dimensionality and overall computational cost \cite{wang2022align}.

\begin{figure}
  \centering
    \includegraphics[width=1\linewidth]{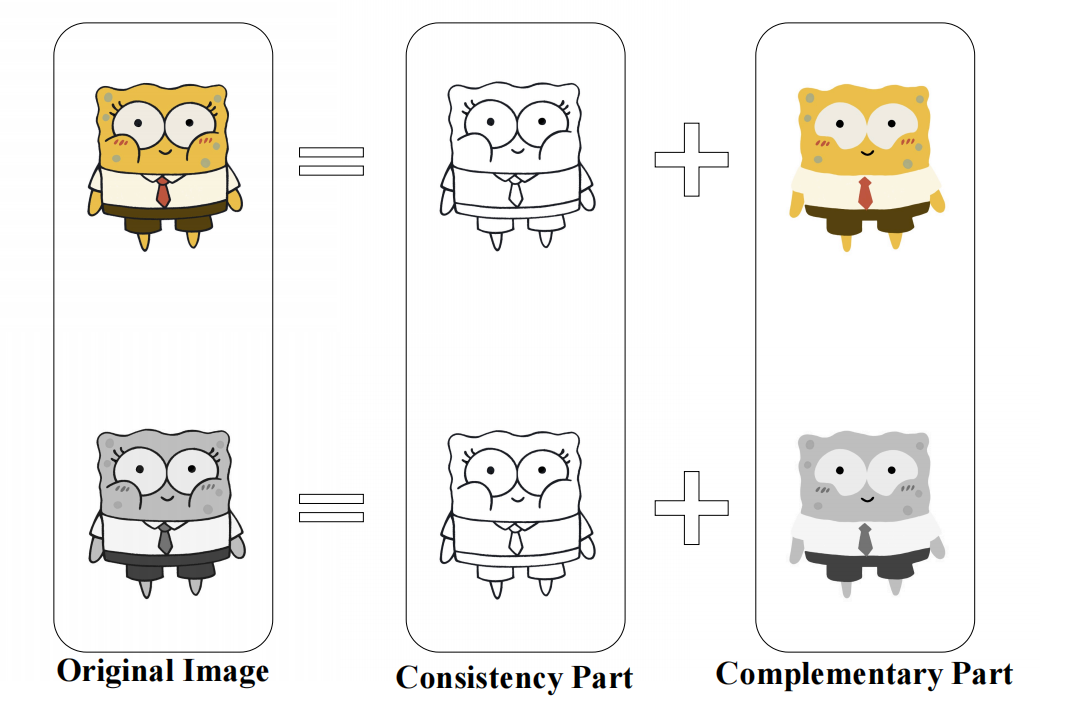}
  \caption{Multi-view data has two core characteristics: consistency and complementarity. The mutual exclusion characteristics of complementary information can be used to assist the model to better learn the consensus information between views.}
  \label{figure1}
\end{figure}

Based on the distinct designs of anchor architectures and feature fusion strategies, existing anchor-based multi-view clustering approaches can be systematically categorized into three principal classes. 

The first class comprises adaptive anchor methods \cite{liu2024robust,qin2024dual,ji2025incomplete,hu2025structure}. For instance, under an anchor-cluster assumption, \cite{liu2022learning} explicitly constrain anchor points to be clustered according to a consensus cluster indicator matrix. This way, the method jointly optimizes inter-cluster separability and intra-cluster compactness, thereby learning multi-view anchor points that are both discriminative and balanced. The second class consists of methods based on fixed random anchors \cite{zhang2025anchor,cui2023deep,zhang2025max,liang2024clustering}. For example, \cite{zhang2024largescale} employ a two-stage uniform anchor selection strategy to efficiently identify high-quality anchors for large-scale multi-view spectral clustering, whereas \cite{li2019anchors} design a simple anchor construction mechanism to handle partial multi-view clustering with missing data.  The third class encompasses structure-aware anchor methods \cite{li2023cross,ma2024automatic}, which explicitly incorporate structural information into anchor design to more effectively preserve the intrinsic geometric properties of data across multiple views. \cite{lu2022structure} introduce structural diversity constraints and integrate multiple view-specific anchor graphs to enhance clustering performance. \cite{chen2024multiview} construct a more comprehensive multi-view representation by jointly exploiting the attribute characteristics of the anchors and the structural relationships among anchors, thereby improving multi-view clustering effectiveness. Collectively, these three classes of methods dynamically generate anchors based on the underlying data distribution, simplify anchor construction through random sampling, and refine anchor quality via the integration of graph structure and local associations, enabling flexible adaptation to multi-view clustering tasks of varying complexity.

Although anchor-based multi-view clustering algorithms have achieved satisfactory performance in practical applications, existing research has primarily focused on the construction and optimization of anchor matrices, largely overlooking the intrinsic connection between multi-view data characteristics and the information mining modeling process \cite{Liu2022EfficientOPMC}. Compared with traditional clustering paradigms, anchor-based methods inevitably discard substantial fine-grained information during the data subsampling stage, which limits the completeness and expressiveness of the final clustering representation. Furthermore, current approaches fail to fully exploit the heterogeneous and discriminative information embedded in view-specific complementary features \cite{ren2026enhancing}. To address these limitations, we propose a Complementary Information Guided Anchor-based Multi-view Clustering method (CIGA-MvC). This framework adopts an anchor-based sampling mechanism to reduce computational complexity and introduces a complementary information regularization term to explicitly strengthen complementarity across different views, thus boosting the independence and heterogeneity of view-specific information. Unlike previous methods, this framework aims to reduce the interdependence among view-specific components rather than enforce statistical independence. Specifically, we take the anchor matrix as an information carrier to realize cross-view collaborative constraints, support the adaptive identification of robust shared feature structures across multiple views, and further elevate the overall performance of multi-view clustering. The main contributions of this paper are summarized as follows:

\begin{itemize}
\item We find that existing anchor-based multi-view clustering methods lack explicit modeling of complementary information. This paper innovatively explores discriminative features with modal complementarity in an explicit manner and jointly optimizes consistent representations across views, effectively enhancing clustering performance.

\item We introduce a collaborative optimization framework that incorporates complementary information constraints into the anchor-based clustering paradigm. The proposed framework mitigates the computational burden on large-scale datasets through the use of anchor structures and jointly integrates cross-view global information with view-specific complementary cues.

\item We perform extensive experiments demonstrating that the proposed framework yields a substantial improvement in multi-view clustering accuracy. Furthermore, the complementary guidance module exhibits strong generalization capability when integrated into other multi-view clustering algorithms.
\end{itemize}

\begin{figure*}
  \centering
    \includegraphics[width=0.8\linewidth]{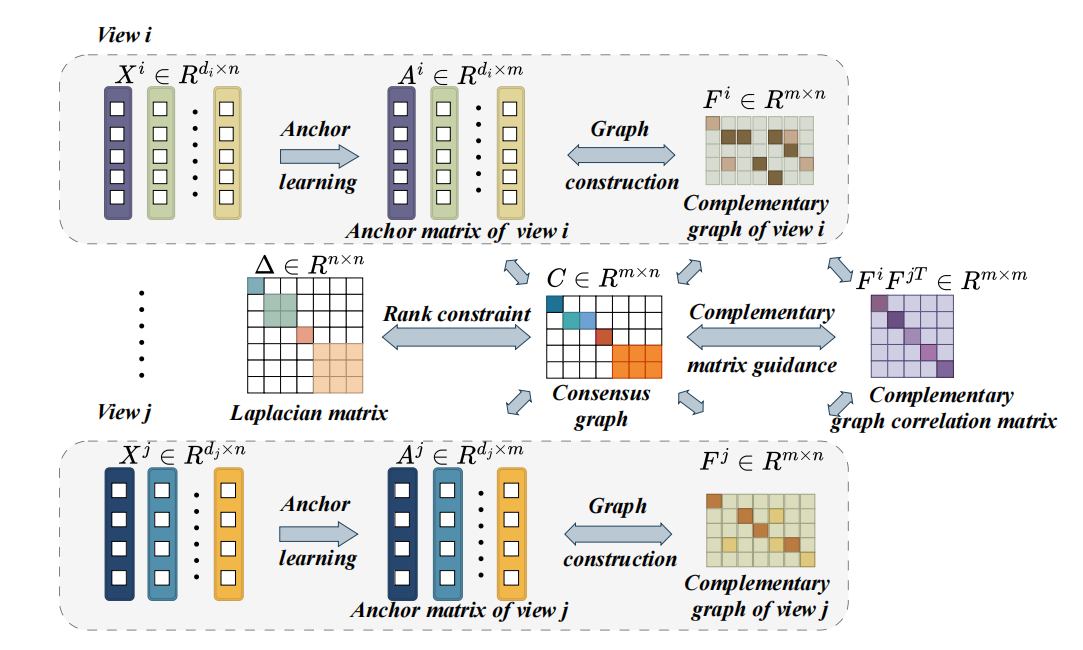}
  \caption{The framework is based on multi-view anchor learning. Firstly, an initial anchor set is constructed by adaptive sampling, and then the consistent anchor graph and complementary anchor graph in multi-view data are learned to capture the common structure and difference information between views. Then, the two types of graphs are jointly optimized and fused, and finally the unified representation for clustering is output while taking into account the consistency and complementarity.}
  \label{figure2}
\end{figure*}

\section{Related Work}

\subsection{Anchor-Expressive Graph Clustering}
\label{Anchor-Expressive Graph Clustering}
Anchor multi-view clustering is an efficient clustering paradigm for large-scale multi-view data \cite{shu2022self,xia2022tensorized}. The core is to select a small number of representative samples from each view as anchors, and build a sample-anchor bipartite graph with anchor points as Bridges, which integrates consistency and complementarity information of multiple views \cite{kang2020large}. The original high-complexity calculation of the full-sample similarity matrix is transformed into the optimization and clustering of the low-rank anchor graph, which significantly reduces the time and space complexity. Meanwhile, the clustering quality is improved by anchor learning, weighting or structural constraints \cite{li2021anchor}, which is both efficient and scalable, and can effectively deal with large-scale, high-dimensional and partial view missing data clustering tasks \cite{cui2023deep}.

When the anchor mechanism is introduced into the multi-view graph clustering task, it does not need to construct a global complete self-expression association graph, but relies on each view to independently establish the association expression structure between the sample and the anchor. Given a multi-view dataset of \(N\) views \( \{\mathbf{X}^{(v)}\}^N_{v =1}\), where \(\mathbf{X}^{(v)}\in \mathbb{R}^{d_v \times n}\), \(d_v\) are the dimensions of the \(v\)-th view and \(n\) is the number of dataset samples.

\begin{equation}
\begin{aligned}
\min_{\mathbf{Z}^{(v)},\mathbf{Z}} \quad & \sum_{v=1}^{N} \left\| \mathbf{X}^{(v)} - \mathbf{A}^{(v)} \mathbf{Z}^{(v)} \right\|_F^2 + \Omega\left( \mathbf{Z}^{(v)}, \mathbf{Z} \right), \\
&\quad\text{s.t.} \quad  \mathbf{Z}^{(v)} \ge 0, \left( \mathbf{Z}^{(v)} \right)^\top \mathbf{1} = \mathbf{1},
\end{aligned}
\label{eq1}
\end{equation}
where $\mathbf{A}^{(v)} \in \mathbb{R}^{d_v \times m}$ is the anchor matrix composed of $m$ selected anchors; $\mathbf{Z}^{(v)} \in \mathbb{R}^{m \times n}$ and $\mathbf{Z} \in \mathbb{R}^{m \times n}$ denote the anchor map in the $v$-th view and the fused anchor map, respectively. $\Omega(\cdot)$ denotes the various fusion regularization terms. Because these methods can avoid constructing a complete $n \times n$ graph, they only need to construct an anchor graph $\mathbf{Z}$ of size $m \times n$, which significantly reduces the computational cost to $O(nm^3)$ time complexity and $O(nm^2)$ post-processing time complexity. Due to its linear complexity, the anchor graph clustering method has excellent scalability and can effectively deal with large-scale data tasks.

\subsection{Consistent Anchor Graph Learning}

Anchor graph learning provides an efficient scheme with linear complexity for large-scale multi-view graph clustering, and consistent anchor graph learning is the key branch for cross-view fusion and robust representation \cite{liu2024robust,wang2025scalable}. The core goal is to learn a stable, noise-free, and clearly structured consensus anchor graph from multi-view heterogeneous data, while taking into account efficiency and clustering quality.

Consistent anchor graph learning breaks through the above limitations by jointly modeling consensus structure and view-specific: the anchor graph of each view is explicitly decomposed into a globally consistent part and a view-specific part, which are alternately optimized under a unified framework to automatically filter out view-specific noise and output a robust consensus anchor graph. To achieve clustering without post-processing, the paradigm further imposes a \(k\)-connectivity rank constraint on the Laplacian matrix of the consensus anchor graph, so that the graph directly forms \(k\) connected components, and the cluster label can be generated by graph search in one step to avoid the performance loss caused by post-processing \cite{Liu2022EfficientOPMC,constrained_laplacian_rank_is2015}.

\section{The Proposed Method}

This section focuses on an anchor-based complementary information guided multi-view clustering method. To further validate the effectiveness and generalization performance of our approach, we integrate it into the non-anchor baseline model STONE for comparative experiments; detailed theoretical derivations and experimental settings are provided in the supplementary material.

\subsection{Decoupling Complementary Information}

In the scenario of multi-view datasets proposed in the same section \ref{Anchor-Expressive Graph Clustering}, for each view we can decompose it into the superposition of a consistent part and a complementary part. Its simple formulaic expression is as follows:

\begin{equation}
  \mathbf{X}^{(v)} = \mathbf{A}^{(v)}\mathbf{C} + \mathbf{A}^{(v)}\mathbf{F}^{(v)},
  \label{eq2}
\end{equation}
among them, $\mathbf{C} \in \mathbb{R}^{m\times n}$ represents the consensus feature component of multiple views, and $\mathbf{F}^{(v)} \in \mathbb{R}^{m\times n}$ represents the unique complementary feature component of each view. Most existing late fusion methods usually first separately mine the local consensus information $\mathbf{C}^{(v)} \in \mathbb{R}^{m\times n}$ of each view and then fuse and integrate multiple sets of view consensus. However, this approach does not change the core assumption of multi-view learning: the consensus component inherently possesses strong correlation characteristics and is responsible for carrying the globally unified structural information shared by all views. Different from this step-by-step consensus extraction approach, this paper directly constructs a globally unified consensus representation $\mathbf{C}$ to efficiently depict the strong correlation common features across views.

To ensure that each complementary component retains its unique specificity in various views, it is necessary to decouple the private information of different views from each other. Therefore, this paper expects that there be significant differences and weak correlations among each complementary component. Any two complementary components $\mathbf{F}^{(i)}$ and $\mathbf{F}^{(j)}$ should satisfy the following constraint relationship.

\begin{equation}
  \max \quad \left\| \mathbf{F}^{(i)} - \mathbf{F}^{(j)} \right\|_F^{2},
  \label{eq3}
\end{equation}
through simple simplification and transformation, we can obtain:

\begin{equation}
  \max \quad \|\mathbf{F}^{(i)}\|_F^{2} + \|\mathbf{F}^{(j)}\|_F^{2} - 2\operatorname{tr}(\mathbf{F}^{(i)}\mathbf{F}^{(j)\top}),
  \label{eq4}
\end{equation}
as can be seen from formula \eqref{eq4}, to ensure that each complementary component has significant differences and is weakly correlated with each other, it can be achieved in two ways: one is to increase the value of each complementary component itself, and the other is to expand the differences between complementary components. However, the core purpose of introducing complementary components is to mine higher-quality consistent features, so it is still necessary to compress the proportion and value size of each complementary component as much as possible. Therefore, only by expanding the differences between complementary components can the constraints of component differentiation and weak correlation be met. Ultimately, we only use the following module as the complementary component constraint:

\begin{equation}
  \min \quad \operatorname{tr}\big(\mathbf{F}^{(i)}\mathbf{F}^{(j)\top}\big).
  \label{eq5}
\end{equation}

\subsection{Complementary Information-Guided Anchor Multi-view Clustering}

The complementary component module has good versatility and can be adapted to various multi-view clustering algorithms. Meanwhile, the consistent anchor graph learning method \cite{liu2024robust} naturally has the decoupling ability of consensus and complementary features, so this method is selected as the backbone network in this paper, and the specific expression is as follows:

\begin{equation}
\begin{aligned}
&\min_{\mathbf{C}, \mathbf{F}^{(v)}, \mathbf{A}^{(v)}} \quad  \sum_{v=1}^{N} \left\| \mathbf{X}^{(v)} - \frac{1}{2} \mathbf{A}^{(v)} \left( \mathbf{C} + \mathbf{F}^{(v)} \right) \right\|_F^2 \\
&\quad\quad\quad\quad\quad+ \lambda \left\| \mathbf{F}^{(v)} \right\|_F^2,  \\
&\quad\quad\text{s.t.} \quad  {\mathbf{A}^{(v)}}^\top \mathbf{A}^{(v)} = \mathbf{I}, \ \mathbf{C} \ge 0, \ \mathbf{C}^\top \mathbf{1} = \mathbf{1}, \\ 
&\quad\quad\quad\quad\quad\quad\mathbf{F}^{(v)} \ge 0, \ {\mathbf{F}^{(v)}}^\top \mathbf{1} = \mathbf{1}, 
\end{aligned}
\label{eq7}
\end{equation}
on this basis, the complementary component module designed in this paper is embedded in formula \eqref{eq7}, and the corresponding normalization operation is completed. As shown in Figure \ref{figure2}, the following final form is obtained:

\begin{equation}
\label{eq8}
\begin{aligned}
\min_{\mathbf{C}, \mathbf{F}^{(v)}, \mathbf{A}^{(v)}} \quad & \sum_{v=1}^{N} \Bigg(
\left\| \mathbf{X}^{(v)} - \frac{1}{2} \mathbf{A}^{(v)} \left( \mathbf{C} + \mathbf{F}^{(v)} \right) \right\|_F^2
 \\
& + \lambda \left\| \mathbf{F}^{(v)} \right\|_F^2 \\
& + \frac{2\alpha}{N-1} \sum_{j \neq v} \operatorname{tr}\left( \mathbf{F}^{(v)} \mathbf{F}^{(j)\top} \right)
\Bigg), \\
\text{s.t.} \quad &{\mathbf{A}^{(v)}}^\top \mathbf{A}^{(v)} = \mathbf{I}, \mathbf{C} \ge 0, \quad \mathbf{C}^\top \mathbf{1} = \mathbf{1}, \\
& \quad\quad\mathbf{F}^{(v)} \ge 0, \quad {\mathbf{F}^{(v)}}^\top \mathbf{1} = \mathbf{1}, \\
&\quad\quad \operatorname{rank}(\Delta) = m + n - k,
\end{aligned}
\end{equation}
where $\Delta$ is the normalized Laplacian matrix of the augmented graph $\mathbf{G}$, $\lambda$ and $\alpha$ are the trade-off coefficients that constrain the complementary components and the balance coefficients controlling the correlation of complementary components, respectively. According to reference \cite{xia2022tensorized}, the construction formula of $\Delta$ is $\Delta=\mathbf{I}-\mathbf{D}^{-\frac{1}{2}}\mathbf{G}\mathbf{D}^{-\frac{1}{2}}$, where $\mathbf{D}$ denotes the diagonal matrix corresponding to $\mathbf{G}$. The augmented graph $\mathbf{G}$ is defined as follows:

\begin{equation}
  \mathbf{G} = \begin{bmatrix}
  \mathbf{0} & \mathbf{C}^\top \\
  \mathbf{C} & \mathbf{0}
  \end{bmatrix}.
  \label{eq9}
\end{equation}

In the proposed method, we directly take the matrix $\mathbf{C}$ as the input to Tarjan's algorithm and obtain the final clustering result by identifying its corresponding $k$ strongly connected components without additional post-processing steps \cite{nie2016constrained,tarjan1972depth}. The soundness of this approach rests on a key equivalence relation: the matrix $\mathbf{C}$ constructed from a graph $\mathbf{G}$ has the same number of connected components as the graph $\mathbf{G}$ itself. The number of connected components of graph $\mathbf{G}$ is exactly consistent with the number of zero eigenvalues of matrix $\Delta$. Thus, the rank constraint imposed on the matrix $\Delta$ is essentially equivalent to imposing a connectivity constraint on the matrix $\mathbf{C}$, which ensures that the algorithm output contains exactly $k$ clusters.

\subsection{Optimization}
\label{Optimization}

In the case of imposing nonlinear constraints on $\mathbf{\Delta}$, problem \eqref{eq8} is difficult to solve. We introduce the clustering indicator embedding matrix $\mathbf{P}\in \mathbb{R}^{(m+n)\times k}$. According to \cite{fan1950theorem}, we can rewrite the formula as follows:

\begin{equation}
\label{eq000}
\begin{aligned}
\min_{\mathbf{C}, \mathbf{F}^{(v)}, \mathbf{A}^{(v)}} \quad & \sum_{v=1}^{N} \Bigg(
\left\| \mathbf{X}^{(v)} - \frac{1}{2} \mathbf{A}^{(v)} \left( \mathbf{C} + \mathbf{F}^{(v)} \right) \right\|_F^2
 \\
& + \lambda \left\| \mathbf{F}^{(v)} \right\|_F^2 \\
& + \frac{2\alpha}{N-1} \sum_{j \neq v} \operatorname{tr}\left( \mathbf{F}^{(v)} \mathbf{F}^{(j)\top} \right)
\Bigg)\\
&+ \beta \mathrm{tr}\left(\mathbf{P}^\top\mathbf{\Delta}\mathbf{P}\right) , \\
\text{s.t.} \quad &{\mathbf{A}^{(v)}}^\top \mathbf{A}^{(v)} = \mathbf{I}, \mathbf{C} \ge 0, \quad \mathbf{C}^\top \mathbf{1} = \mathbf{1}, \\
&  \mathbf{F}^{(v)} \ge 0, \quad {\mathbf{F}^{(v)}}^\top \mathbf{1} = \mathbf{1}, \quad \mathbf{P}^\top \mathbf{P} = \mathbf{I}_k,
\end{aligned}
\end{equation}

Due to page limits, full optimization procedures and pseudocode are deferred to the supplementary material.

\subsection{Complexity Analysis}

Thanks to its linear space complexity and sample-linear time complexity, the proposed CIGA-MvC achieves strong efficiency on large-scale datasets. Full derivations for space and time complexity are placed in the supplementary material to save page space, where we analyze the storage overhead of core matrices and decompose the computational cost of each optimization subproblem, such as matrix multiplication and consensus graph learning. As all hyperparameters in the complexity formulas are far smaller than the total sample count n, the memory and runtime costs both scale linearly with sample size, which allows our method to efficiently process large-scale multi-view data.

\section{Experiment}

All experiments are repeated 10 times with unified fixed random seeds to guarantee fair comparison. Standard deviations and statistical significance test results are omitted here due to page space constraints, and all supplementary statistics will be supplemented in the camera-ready manuscript.

\subsection{Experimental Setup}

\textbf{Datasets: }For the clustering experiments, we adopted eight datasets: Dermatology, Flower17, Caltech101-7, Caltech101-20, Scene, Caltech101-all, VGGFace2-50 and CIFAR10. The details of these datasets are detailed in Table \ref{Datasets-table}.

\begin{table}
  \centering
  \begin{tabular}{lllll}
    \toprule
    Datasets        & Type     & Samples    & Clusters     & Views      \\
    \midrule
    Dermatology     & Text     & 358        & 6            & 2          \\
    Flower17        & Object   & 1360       & 17           & 7          \\
    Caltech101-7    & Object   & 1474       & 7            & 6          \\
    Caltech101-20   & Object   & 2386       & 20           & 6          \\
    Scene           & Scene    & 2688       & 8            & 4          \\
    Caltech101-all  & Object   & 9144       & 102          & 6          \\
    VGGFace2-50     & Object   & 34027      & 50           & 4          \\
    CIFAR10         & Object   & 60000      & 10           & 7          \\
    \bottomrule
  \end{tabular}
    \caption{Overview of Statistical Features for eight Datasets.}
  \label{Datasets-table}
\end{table}

\begin{table*}[!t]
\centering
\setlength{\tabcolsep}{3pt}
\renewcommand{\arraystretch}{0.9}
\sisetup{table-format=2.2, tight-spacing=true}
\resizebox{\textwidth}{!}{%
\begin{tabular}{llccccccccc}
\toprule
\multicolumn{11}{c}{\textbf{ACC}} \\
\midrule
Category & Method & Year & Dermatology & Flower17 & Caltech101-7 & Caltech101-20 & Scene & Caltech101-all & VGGFace2-50 & CIFAR10  \\
\midrule
\multirow{3}{*}{\makecell{Traditional\\Multi-view}}
& MvC-BDGF & 2025 & 90.33                   & 47.28                   & 85.14                   & 33.78                   & 55.51                   & 29.19                   & {-}                       & {-}  \\
& FMGM     & 2024 & 73.18                   & 44.26                   & 58.92                   & 60.84                   & 62.98                   & \underline{33.55} & 12.11                   & \underline{33.13}  \\
& SMVSC    & 2021 & 90.78                   & 27.13                   & 72.04                   & 61.32                   & 63.32                   & 27.50                   & 11.20                   & 29.20  \\
\midrule
\multirow{2}{*}{\makecell{Anchor\\Graph}}
& RCAGL    & 2024 & \underline{94.41} & 43.75                   & \underline{88.19} & \underline{63.87} & 63.98                   & 32.11                   & 12.56                   & 32.89  \\
& UDBGL    & 2023 & 30.73                   & 37.72                   & 54.20                   & 46.69                   & \textbf{67.78}  & 21.27                   & 12.31                   & 29.84  \\
\midrule
\multirow{2}{*}{\makecell{Lightweight\\Anchor}}
& ALPC     & 2025 & 67.60                   & 37.13                   & 34.12                   & 29.97                   & 36.16                   & 32.84                   & 8.82                    & 22.07  \\
& JetBGC   & 2025 & 93.61                   & \underline{52.50} & 32.93                   & 44.50                   & 53.72                   & 23.91                   & \textbf{16.35}  & 27.50  \\
\midrule
& Ours     & -    & \textbf{96.09}  & \textbf{53.08}  & \textbf{93.62}  & \textbf{71.96}  & \underline{64.09} & \textbf{38.00}     & \underline{12.60}  & \textbf{33.16}  \\
\midrule
\multicolumn{11}{c}{\textbf{NMI}} \\
\midrule
\multirow{3}{*}{\makecell{Traditional\\Multi-view}}
& MvC-BDGF & 2025 & 88.64                   & 42.20                   & 68.43                   & 31.23                   & 50.28                   & 30.86                   & {-}                       & {-}  \\
& FMGM     & 2024 & 70.10                   & 46.14                   & 56.07                   & \underline{65.81}                   & 52.36                   & \textbf{48.75}  & 14.12                   & \textbf{22.08}  \\
& SMVSC    & 2021 & 81.82                   & 25.78                   & 57.94                   & 58.73                   & 51.67                   & 35.10                   & 13.57                   & 18.37  \\
\midrule
\multirow{2}{*}{\makecell{Anchor\\Graph}}
& RCAGL    & 2024 & 89.47                   & 44.25                   & \underline{72.61} & 58.74                   & 55.65                   & 41.72                   & 15.40                   & 20.02 \\
& UDBGL    & 2023 & 16.73                   & 37.41                   & 53.31                   & 52.58                   & 52.45                   & 38.43                   & 14.27                   & 19.60  \\
\midrule
\multirow{2}{*}{\makecell{Lightweight\\Anchor}}
& ALPC     & 2025 & 78.26                   & 40.53                   & 26.35                   & 31.57                   & 26.66                   & 36.97                   & 8.10                    & 19.16  \\
& JetBGC   & 2025 & \underline{89.69} & \underline{49.57} & 35.54                   & 61.05 & \textbf{56.68}  & 46.48                   & \textbf{19.26}  & 14.78  \\
\midrule
& Ours     & -    & \textbf{91.20}   & \textbf{55.62}  & \textbf{81.64}  & \textbf{69.79}  & \underline{55.68} & \underline{48.74} & \underline{15.43} & \underline{20.19}  \\
\midrule
\multicolumn{11}{c}{\textbf{Purity}} \\
\midrule
\multirow{3}{*}{\makecell{Traditional\\Multi-view}}
& MvC-BDGF & 2025 & 92.34                   & 47.87                   & 87.24                   & 33.95                   & 65.51                   & 49.57                   & {-}                       & {-}  \\
& FMGM     & 2024 & 73.46                   & 45.07                   & 86.23                   & 79.21                   & 63.21                   & 44.35                   & 13.02                   & \underline{37.93}  \\
& SMVSC    & 2021 & 90.78                   & 27.88                   & 87.72                   & 69.99                   & 66.00                   & 33.95                   & 11.46                   & 32.40  \\
\midrule
\multirow{2}{*}{\makecell{Anchor\\Graph}}
& RCAGL    & 2024 & 94.41                   & 51.18                   & \underline{91.92} & \underline{85.04} & \underline{71.98} & \underline{50.76} & \underline{17.45} & 37.17  \\
& UDBGL    & 2023 & 83.24                   & 43.60                   & 56.58                   & 59.97                   & 67.78                   & 44.62                   & 13.29                   & 31.61  \\
\midrule
\multirow{2}{*}{\makecell{Lightweight\\Anchor}}
& ALPC     & 2025 & 82.68                   & 38.09                   & 76.12                   & 55.91                   & 39.21                   & 36.17                   & 9.44                    & 23.23  \\
& JetBGC   & 2025 & \underline{94.89} & \underline{54.13} & 81.37                   & 75.90                   & 54.99                   & 43.52                   & 17.23                   & 28.59  \\
\midrule
& Ours     & -    & \textbf{96.09}  & \textbf{62.72}  & \textbf{95.25}  & \textbf{86.42}  & \textbf{72.13}  & \textbf{56.23}  & \textbf{17.55}  & \textbf{38.23}  \\
\midrule
\multicolumn{11}{c}{\textbf{F-score}} \\
\midrule
\multirow{3}{*}{\makecell{Traditional\\Multi-view}}
& MvC-BDGF & 2025 & 90.56                   & 30.99                   & 86.58                   & 28.28                   & 42.54                   & 25.50                   & {-}                       & {-}  \\
& FMGM     & 2024 & 74.98                   & 32.35                   & 60.72                   & 57.12                   & 50.95                   & \textbf{34.27}  & 5.86                    & 21.22  \\
& SMVSC    & 2021 & 84.08                   & 17.53                   & 68.18                   & \underline{69.99} & 49.35                   & 22.24                   & 5.97                    & 22.06  \\
\midrule
\multirow{2}{*}{\makecell{Anchor\\Graph}}
& RCAGL    & 2024 & 91.58                   & 27.94                   & \underline{88.19} & 64.74                   & 52.45                   & 18.81                   & 6.52                    & \underline{22.15}  \\
& UDBGL    & 2023 & 30.87                   & 24.28                   & 55.74                   & 41.18                   & \textbf{53.43}  & 6.67                    & 5.85                    & 16.12  \\
\midrule
\multirow{2}{*}{\makecell{Lightweight\\Anchor}}
& ALPC     & 2025 & 71.05                   & 25.77                   & 36.51                   & 26.20                   & 30.00                   & 24.31                   & 3.69                    & 14.57  \\
& JetBGC   & 2025 & \underline{91.93} & \underline{36.03} & 37.40                   & 35.40                   & 44.13                   & 17.17                   & \textbf{8.37}   & 17.39  \\
\midrule
& Ours     & -    & \textbf{93.21}  & \textbf{43.88}  & \textbf{94.59}  & \textbf{77.27}  & \underline{52.53} & \underline{32.99} & \underline{6.63}  & \textbf{22.33}  \\
\bottomrule
\end{tabular}
}
\caption{Clustering Performance on 8 Datasets}
\label{tab2}
\end{table*}

\begin{figure*}
  \centering
    \includegraphics[width=1\linewidth]{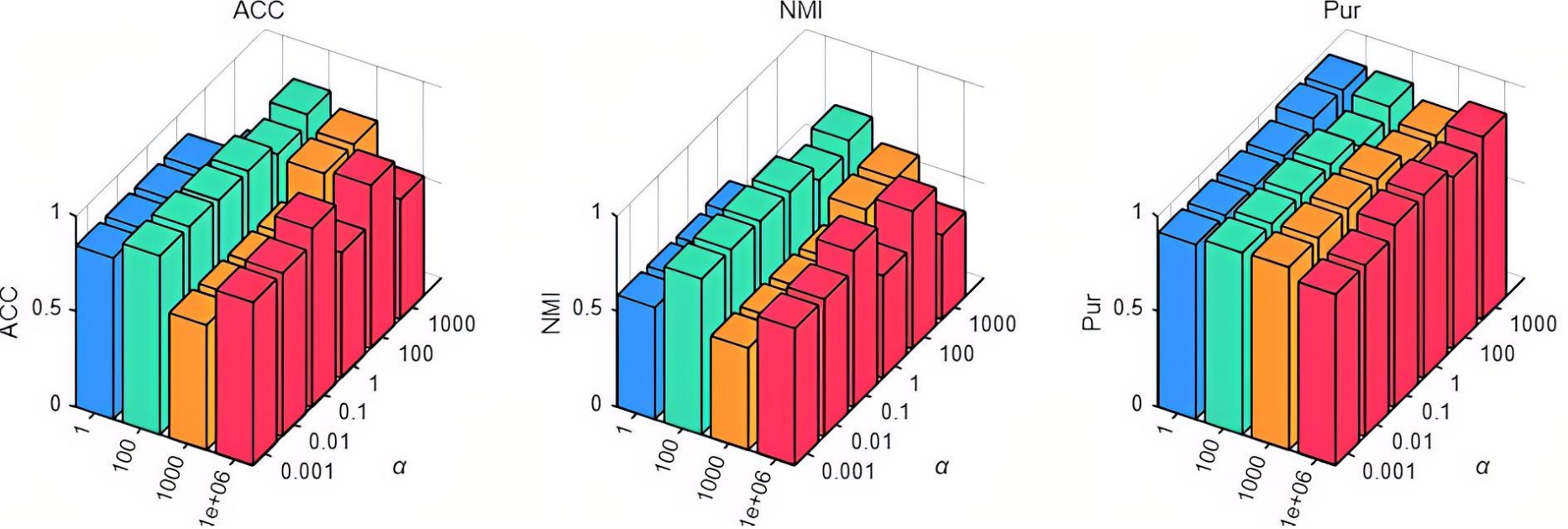}
  \caption{Sensitivity analysis of CIGA-MvC model to balance parameters \(\alpha\) and \(\lambda\) in Caltech101-7 dataset.}
  \label{figure3}
\end{figure*}

\textbf{Baselines:} In this paper, seven SOTA methods are used for comparison: ALPC\cite{chen2025anchor}, JetBGC\cite{li2025jetbgc}, MvC-BDGF\cite{xin2025multiview}, RCAGL\cite{liu2024robust}, FMGM\cite{lu2023fast}, UDBGL\cite{fang2023efficient}, and SMVSC\cite{sun2021scalable}. Among them, MvC-BDGF, FMGM and SMVSC are traditional multi-view clustering methods. RCAGL and UDBGL focus on consistent anchor graph learning, while ALPC and JetBGC are lightweight anchor-based variants with linear complexity.

\textbf{Evaluation Metrics: }To comprehensively evaluate the clustering quality, we used four evaluation metrics, namely ACC, NMI, Purity, and F-score. Higher values of these metrics indicate better clustering quality.

\textbf{Implementation Overview: }In the basic experimental setting, all hyperparameters are finely tuned according to the general strategy of the existing mainstream literature, and we tune the other parameters according to the
recommendations in the respective papers. For the proposed CIGA-MvC method, there are three key hyperparameters: the number of anchors m, the trade-off coefficient lambda used to constrain the complementary components, and the balance coefficient \(\alpha\) to control the correlation of complementary components. Among them, the number of anchors was selected in a reasonable interval \([m,2m,3m]\). The search range for \(\lambda\) is set to \(\{1,100,10^3,10^6\}\). \(\alpha\)  is based on the interval \(\{1000,100,1,0.1,0.01,0.001\}\). The overall model experiment process is completed based on MATLAB 2025b on a computer equipped with i5-13600kf processor and 32GB memory.

\subsection{Comparison of Clustering Performance}

Table \ref{tab2} shows the quantitative performance of the proposed CIGA-MvC method and various comparison methods on the multi-view clustering task. The optimal results are marked in bold, and the suboptimal results are marked in underline. The symbol "-" indicates that the algorithm cannot be executed on this dataset due to memory overhead. Based on the experimental results, the following conclusions can be drawn.

According to the clustering performance results in Table \ref{tab2}, the proposed CIGA-MvC method demonstrates significant advantages across most datasets, achieving optimal or near-optimal results multiple times on four key metrics—ACC, NMI, Pur, and F-score. Its overall performance is notably superior to that of baseline methods. For instance, CIGA-MvC achieves the best performance on Dermatology, Caltech101-7, Caltech101-20, Caltech101-all, and CIFAR10 datasets, while remaining highly competitive on Flower17, Scene, and VGGFace2-50 datasets. In contrast, traditional multi-view methods (e.g., MvC-BDGF and SMVSC) are limited by their inter-view information modeling approaches, resulting in insufficient generalization ability in high-dimensional or multi-modal scenarios, or being unable to handle large-scale data due to memory constraints. On the other hand, prompt learning methods (e.g., RCAGL and UDBGL) and knowledge distillation methods (e.g., JetBGC and ALPC) show degraded performance on certain datasets, further validating the effectiveness and robustness of CIGA-MvC in complex multi-perspective settings.

Further analysis from the indicator dimension shows that CIGA-MvC also shows a stable lead in NMI, Pur and F-score. For example, on Dermatology dataset, its NMI and Pur reach 91.20 and 96.09 respectively. It is significantly higher than the suboptimal JetBGC (NMI 89.69) and RCAGL (Pur 94.41). On the Caltech101-7 dataset, its NMI, Pur and F-score are all ahead of other methods by a large margin, indicating that the proposed method can not only accurately match the clustering labels, but also effectively mine the complementary information between views, and improve the consistency and purity of clustering results. Meanwhile, CIGA-MvC achieves the best results in ACC and F-score on large-scale datasets such as CIFAR10, while some comparison methods cannot run or their performance is greatly reduced due to memory limitations, which further reflects the efficiency and scalability of the proposed method when dealing with large-scale data.

\subsection{Ablation Analysis}

\begin{table}[tbp]
\centering
\small
\setlength{\tabcolsep}{2pt}
\renewcommand{\arraystretch}{0.8}
\begin{tabular}{ccc ccc ccc}
\toprule
\multicolumn{3}{c}{Components} & \multicolumn{3}{c}{Caltech101-20} & \multicolumn{3}{c}{Flower17} \\
\midrule
$L_{1}$ & $L_{2}$ & $L_{3}$ & ACC & NMI & Pur & ACC & NMI & Pur\\
\midrule
\checkmark & \sffamily \texttimes & \sffamily \texttimes & 52.13 & 59.65 & 60.26 & 38.67 & 45.38 & 59.48\\
\checkmark & \checkmark & \sffamily \texttimes & 65.33 & 63.48 & 84.45 & 50.79 & 52.98  & 60.5\\
\checkmark & \sffamily \texttimes & \checkmark & 54.94 & 61.12 & 63.03 & 42.94 & 47.32  & 59.33\\
\checkmark & \checkmark & \checkmark & \textbf{71.96} & \textbf{69.79} & \textbf{86.42} & \textbf{53.08} & \textbf{55.62}  & \textbf{62.72}\\
\bottomrule
\end{tabular}
\caption{Ablation Studies of CIGA-MvC}
\label{tab:ablation_stmvc}
\end{table}

To validate the effectiveness of the complementary guidance mechanism, we conducted ablation experiments on the three loss components \(L_{1}\), \(L_{2}\), and \(L_{3}\) in the objective function of formula \eqref{eq8}, evaluating the contribution of each module on two multi-view datasets: Caltech101-20 and Flower17. When only the reconstruction loss \(L_{1}\) was used, all clustering metrics reached their lowest levels, indicating that reconstruction constraints alone are insufficient to capture shared clustering structures across views. Introducing the consistency maximization loss \(L_{2}\) on top of \(L_{1}\) significantly improved clustering performance, confirming its core role in achieving cross-view feature alignment and enhancing representation discriminability; in contrast, combining only \(L_{1}\) with the complementary guidance loss \(L_{3}\) yielded only marginal performance gains, verifying that \(L_{3}\) cannot replace the essential function of \(L_{2}\). When all three losses were jointly optimized, the model achieved optimal results across all evaluation metrics including ACC, NMI, and Pur. These results demonstrate clear complementarity among the three losses, whose synergistic interaction fully exploits the intrinsic clustering relationships in multi-view data and validates the rationality and effectiveness of our joint multi-loss optimization framework.

\subsection{Convergence Analysis}

Due to the bilinear and rank constraints, our multi-view clustering objective function is non-convex and solved via a block alternating minimization method. The theorem provides two key convergence conditions: the loss function has a lower bound, and each block update strictly decreases the objective value. The chain of inequalities (39)–(43) proves that the objective function monotonically decreases, and combined with its boundedness, ensures that the algorithm converges to a local stationary point. All mathematical derivations in the theorem are moved to the supplementary material, while the illustrations in the supplementary material provide empirical convergence validation on real datasets.

\subsection{Sensitivity Analysis}





To investigate the impact of key hyperparameters on the clustering performance of the proposed model, we conduct parameter sensitivity analysis of the regularization coefficient \(\lambda\) and the multi-view complementary guidance coefficient \(\alpha\) on the Caltech101-7 dataset, with results visualized in Figure \ref{figure3}. Both parameters exert a significant influence on the algorithm's performance.

For \(\lambda\), the model achieves optimal ACC, NMI, and Pur within the moderate range \([1, 100]\), where the regularization term effectively balances model complexity and feature fitting capability. Values that are too small or too large lead to overfitting or underfitting respectively, causing notable performance degradation.

For \(\alpha\), the algorithm maintains stable optimal performance within the range \([10^{-3}, 1]\). Exceeding this range over-emphasizes inter-view consistency and weakens view-specific information, resulting in deteriorated clustering results.

Overall, the model reaches peak performance across all metrics under the parameter combination \(\lambda \in [1, 100]\) and \(\alpha \in [10^{-3}, 1]\), demonstrating good parameter robustness. We fix \(\lambda=1\) and \(\alpha=0.1\) in subsequent experiments to ensure fair and optimal comparative studies.

\section{Conclusion}
This paper proposes a multi-view clustering method based on complementary information, named CIGA-MvC. This method decomposes each view into a shared consensus component and a view-specific component that is complementary, and explicitly utilizes the heterogeneous information that is overlooked by existing anchor point methods to guide the acquisition of excellent consensus representations. At the same time, the anchor point-based modeling achieves efficient cross-view information propagation with linear scalability. Extensive experiments on multiple benchmark datasets show that CIGA-MvC is competitive with the current state-of-the-art methods and, in some cases, even outperforms existing methods.

\section{Acknowledgments}
This work was supported in part by the National Natural Science Foundation of China under Grants U26A20167 and 62306051, the Natural Science Foundation of Shandong Province under Grant ZR2026ZD05, the Taishan Scholars Foundation of Shandong Province under Grant tsqn202507225, the Natural Science Foundation of Chongqing under Grant CSTB2025NSCQ-GPX0857, and the Open Fund of Key Laboratory of Complex Systems Optimization and Intelligent Control of Chongqing Municipal Education Commission.

\bibliography{ref}

\end{document}